%% file: main.tex
\documentclass{article}
\usepackage[final]{template}

\usepackage[T1]{fontenc}
\usepackage[utf8]{inputenc}
\usepackage{microtype}
\usepackage{amsmath,amssymb}
\usepackage{booktabs}
\usepackage{tabularx}
\usepackage{graphicx}
\usepackage{xcolor}
\usepackage{caption}
\usepackage{adjustbox}
\usepackage{tikz}
\usepackage{url}
\usepackage{afterpage}
\usepackage{hyperref}
\definecolor{linkBlue}{HTML}{24508F}
\hypersetup{colorlinks,linkcolor=linkBlue,citecolor=linkBlue,urlcolor=linkBlue}

\makeatletter
\def\@maketitle{\vbox{\hsize\textwidth
  {\centering\Large\bf \@title\par}
  \lhead{Stochastic Rounding Enables End-to-End Low-Precision Asynchronous RL}
  {\centering\begin{tabular}[t]{c}\bf\rule{\z@}{24pt}\@author\end{tabular}\par}
  \vskip 0.3in minus 0.1in}}
\makeatother

\newcommand{\paperdate}{December 2026}
\newcommand{\collisionlogo}[1][1.0em]{\begin{tikzpicture}[x=#1/32,y=#1/32,baseline={([yshift=-0.33em]current bounding box.center)}]
  \draw[logoInk,line width=1.5*#1/32] (13,18) ellipse[x radius=10,y radius=7,rotate=40];
  \draw[logoRed,line width=1.5*#1/32] (19,14) ellipse[x radius=10,y radius=7,rotate=-40];
\end{tikzpicture}}
\fancypagestyle{firstpage}{%
  \fancyhf{}%
  \fancyhead[L]{\smash{\collisionlogo}~collision.ai}%
  \fancyhead[R]{Preprint \textperiodcentered{} \paperdate}%
  \fancyfoot[C]{\thepage}%
  }

\renewenvironment{abstract}{\vskip.075in\centerline{\large\bf Abstract}\vspace{0.5ex}\par}{\par\vskip 1ex}

\definecolor{colA}{HTML}{111513}\definecolor{colAp}{HTML}{888A89}\definecolor{colB}{HTML}{E49998}
\definecolor{colC}{HTML}{E69F00}\definecolor{colD}{HTML}{C93432}
\definecolor{logoInk}{HTML}{242424}\definecolor{logoRed}{HTML}{C93432}
\newcommand{\armA}{\text{BF16-RN}}
\newcommand{\armAp}{\text{BF16-SR}}
\newcommand{\armB}{\text{FP4-RN}}
\newcommand{\armC}{\text{FP4-SR-fresh}}
\newcommand{\armD}{\text{FP4-SR}}

\input{numbers}

\title{Stochastic Rounding Enables End-to-End Low-Precision\\ Asynchronous RL}
\author{Lejs Behric \\ \normalfont\texttt{lejs@collision.ai}}

\begin{document}
\maketitle
\thispagestyle{firstpage}

\input{sections/abstract}
\input{sections/introduction}
\input{sections/preliminaries}
\input{sections/method}
\input{sections/setup}
\input{sections/results}
\input{sections/analysis}
\input{sections/related}
\input{sections/discussion}
\input{sections/conclusion}

\bibliographystyle{template}
\bibliography{refs}

\clearpage
\appendix
\begin{center}{\LARGE\bfseries Appendix}\end{center}
\vspace{0.5em}
\addcontentsline{toc}{section}{Appendix}
\input{sections/appendix_formats}
\input{sections/appendix_training}
\input{sections/appendix_evaluation}
\input{sections/appendix_results}
\input{sections/appendix_mechanism}

\end{document}

%% file: numbers.tex
\newcommand{\nNVFPvalues}{\ensuremath{20.38\times10^{9}}}
\newcommand{\memRelease}{17.7\,GiB}
\newcommand{\memBF}{48.6\,GiB}
\newcommand{\memRatio}{2.75}
\newcommand{\decodeBF}{112}
\newcommand{\decodeRel}{244--250}
\newcommand{\gCHundred}{\ensuremath{7.5 \pm 1.5}}
\newcommand{\gCOneFifty}{\ensuremath{7.8 \pm 1.6}}
\newcommand{\diffCD}{\ensuremath{-1.4 \pm 0.8}}
\newcommand{\gCnOneFifty}{\ensuremath{2.9 \pm 1.1}}
\newcommand{\ctrlD}{\ensuremath{+1.2 \pm 0.9}}
\newcommand{\realCtrlD}{\ensuremath{+7.6 \pm 1.6}}
\newcommand{\ctrlA}{\ensuremath{+0.7 \pm 0.8}}
\newcommand{\realCtrlA}{\ensuremath{+8.2 \pm 1.7}}
\newcommand{\mirrorD}{\ensuremath{-9.1 \pm 1.7}}
\newcommand{\mirrorS}{\ensuremath{-9.8 \pm 1.8}}
\newcommand{\klAU}{0.00979}
\newcommand{\klANfour}{0.00749}
\newcommand{\klANsixteen}{0.00591}
\newcommand{\klASfour}{0.00218}
\newcommand{\klASsixteen}{0.00176}
\newcommand{\shANfour}{77\%}
\newcommand{\shANsixteen}{60\%}
\newcommand{\shASfour}{22\%}
\newcommand{\shASsixteen}{18\%}
\newcommand{\klDU}{0.00862}
\newcommand{\klDNfour}{0.00656}
\newcommand{\klDNsixteen}{0.00544}
\newcommand{\klDSfour}{0.00227}
\newcommand{\klDSsixteen}{0.00187}
\newcommand{\shDNfour}{76\%}
\newcommand{\shDNsixteen}{63\%}
\newcommand{\shDSfour}{26\%}
\newcommand{\shDSsixteen}{22\%}
\newcommand{\absNearest}{about 60--75\%}
\newcommand{\absStoch}{about 20--25\%}
\newcommand{\stochFactor}{2--3$\times$}
\newcommand{\trajRange}{20{,}000--30{,}000}
\newcommand{\mxfpShareB}{0.7\%}
\newcommand{\denseShareB}{6.9\%}
\newcommand{\exArelS}{\ensuremath{9.0 \pm 1.6}}
\newcommand{\exArelN}{\ensuremath{2.5 \pm 0.7}}
\newcommand{\exArelD}{\ensuremath{+6.5 \pm 1.3}}
\newcommand{\exBS}{\ensuremath{6.6 \pm 1.5}}
\newcommand{\exBN}{\ensuremath{3.3 \pm 0.7}}
\newcommand{\exBD}{\ensuremath{+3.4 \pm 1.2}}
\newcommand{\exDS}{\ensuremath{8.0 \pm 1.1}}
\newcommand{\exDN}{\ensuremath{2.3 \pm 0.7}}
\newcommand{\exDD}{\ensuremath{+5.7 \pm 0.9}}
\newcommand{\exAbfS}{\ensuremath{7.1 \pm 1.5}}
\newcommand{\exAbfN}{\ensuremath{3.6 \pm 0.9}}
\newcommand{\exAbfD}{\ensuremath{+3.4 \pm 0.9}}
\newcommand{\exApS}{\ensuremath{6.1 \pm 1.1}}
\newcommand{\exApN}{\ensuremath{2.5 \pm 0.7}}
\newcommand{\exApD}{\ensuremath{+3.6 \pm 1.0}}
\newcommand{\exApbfS}{\ensuremath{5.6 \pm 1.2}}
\newcommand{\exApbfN}{\ensuremath{2.7 \pm 0.9}}
\newcommand{\exApbfD}{\ensuremath{+2.9 \pm 0.7}}

%% file: sections/abstract.tex
\begin{abstract}
Large language models are increasingly trained and deployed in lower-precision formats such as 4-bit and 8-bit
floating point. Yet most public recipes for reinforcement-learning (RL) post-training still convert such a model to 16-bit
or train adapters on its frozen quantised weights. We show that a model released in a low-precision format can be
post-trained with RL end to end in that format: the rollout engines and the trainer's forward and backward passes use
the low-precision weights, and the result is a model in the release format. The obstacle is a mismatch between the
trainer's full-precision master weights and the low-precision weights that are served. The usual
training-inference diagnostics do not see this mismatch, and it becomes decisive at low precision. Under round-to-nearest, the
usual choice, the small updates of RL post-training are lost at 4 bits: the master weights learn, but the served 4-bit
weights never change. Stochastic rounding of the master weights is a
simple fix that existing RL frameworks can adopt by changing a single step, the rounding at each weight sync. We train Inkling~2~Mini, a 26B-parameter mixture-of-experts model released by Thinking Machines in NVFP4 and
MXFP8, on agentic terminal tasks with widely used default settings and no hyperparameter tuning. Low-precision RL with
stochastic rounding matches 16-bit training on held-out tasks, and its rollout engines hold \memRatio$\times$ less
weight memory and decode about twice as fast. Standard 16-bit recipes have the same problem in a milder form. Stochastic rounding keeps the served model much closer to
the trained master weights than round-to-nearest does: measured by KL divergence from the masters, a round-to-nearest
copy remains \absNearest{} as far from them as the untrained model, a stochastically rounded copy only \absStoch{}.
Rounding the same trained weights stochastically rather than to nearest delivers \stochFactor{} the held-out gain, in
16-bit and in the release format.
\end{abstract}

%% file: sections/introduction.tex
\section{Introduction}\label{sec:intro}

FP8 and NVFP4 pretraining has reached released models
\citep{ling2025every,nvidia2026nemotron3super,deepseek2024v3}, alongside published recipes
\citep{mishra2025mxfp8,nvidia2025nvfp4pretrain}. Inkling~2~Mini
goes further: its expert forward passes ran in NVFP4 from pretraining through RL post-training, and it is deployed in
the precision it was trained in, with its last four layers in MXFP8 \citep{tml2026inkling,tml2026endtoend}.
DeepSeek-V4 and Kimi~K3 apply 4-bit quantisation-aware training to their experts through RL
\citep{deepseek2026v4,kimi2026k3}. Accelerators support these formats natively
\citep{nvidia2025nvfp4blog,nvidia2026threeways,tedocs,amdmi350}. Yet most public recipes do not post-train a released
low-precision model in its own format, and vendor reports \citep{deepseek2026v4,deepseek2026v4flashcard,kimi2026k3,kimi2026k3card} do not state
how master weights are rounded to served weights (Section~\ref{sec:prelim}).

The obstacle is how the weights are rounded. RL post-training typically holds three sets of weights: 32-bit master weights that the optimiser updates, the
weights the trainer computes with, and the weights the rollout engines serve, which usually also become the released
model.
Whether the masters' updates reach the served weights depends on how the masters are rounded. A low-precision format represents far fewer values than a 32-bit one. Its
representable values form its \emph{grid}, and the gap between neighbouring values is a \emph{grid step}. Under round-to-nearest, an update reaches the served
weights only once it exceeds half a grid step. RL updates are small, so the masters learn while the served model lags behind them, a
hidden mismatch. At 4 bits the mismatch can be total. In our 250-update run at learning rate 1e-6, not one 4-bit weight moved. By extrapolation of the
growth of the masters' displacements, the first would move only after thousands of updates (Appendix~\ref{app:mechanism}).
Nearest rounding is the right choice when its errors are random and average out, as when a model trained in higher precision is
quantised once. Here they do not: a weight that starts on the grid and moves less than half a grid step is rounded straight back,
so the error is the update itself. Stochastic rounding
removes this mismatch: in expectation, the served weights equal the masters. With it, a model released in a
low-precision format can be post-trained with RL end to end in that format.

Our method is a form of quantisation-aware training (QAT): full-precision weights are kept, the forward pass uses
their quantised version, and gradients pass through the rounding with a straight-through estimator
\citep{bengio2013estimating,jacob2018quantization}. QAT usually rounds to nearest \citep{jacob2018quantization}. Its usual purpose is to adapt a model to its
quantised form or to make a higher-precision model quantisable \citep{nvidia2025qat,lmsys2025gptoss}. In RL
post-training the quantised model also generates the training data, and the updates are small, so QAT with
round-to-nearest keeps serving the released 4-bit values. What we change is the rounding rule.

We test this on one 26B-parameter mixture-of-experts model released in NVFP4 and MXFP8. We post-train it on agentic
terminal tasks with widely used training settings, in a separate training run for each combination of served
precision and rounding rule. Throughout, \emph{4-bit} and \emph{FP4} refer to this release format when they describe
the whole model. In this format, the routed experts of the first 20 layers, about three quarters of the parameters, are in NVFP4. Those
of the last four layers are in MXFP8, and the remaining weights are in BF16.
At every weight sync, the method (Section~\ref{sec:method})
rounds the master weights stochastically to the release grids, with a threshold fixed per weight.
The loss is computed on the served weights. We
measure the hidden mismatch (Sections~\ref{sec:freeze} and~\ref{sec:masters}). Round-to-nearest effectively freezes the
4-bit weights. A nearest export gets only a quarter to a third of the way from the untrained model to the 32-bit
masters, in 16-bit as in 4-bit. A stochastic export comes close to the masters. In our runs
(Section~\ref{sec:results}), release-format training with stochastic rounding matches 16-bit training with a final stochastic cast.
The same master weights score higher rounded stochastically than to nearest. Control experiments tie the
gain to the learned update.
Concurrent, independent work by \citet{gao2026bf16} identifies the same mismatch for 16-bit serving and also proposes
unbiased rounding. In 16-bit, however, our runs tended to score slightly higher with nearest rounding and a stochastic cast only at the
end than with stochastic rounding throughout. Like \citet{gao2026bf16}, we hypothesise that the lag of nearest rounding
acts as a regulariser, as long as the served weights still move (Section~\ref{sec:discussion}).

%% file: sections/preliminaries.tex
\section{Background and method}\label{sec:prelim}

\subsection{Weights and rounding}

\begin{figure}[t]
\centering
\includegraphics[width=\linewidth]{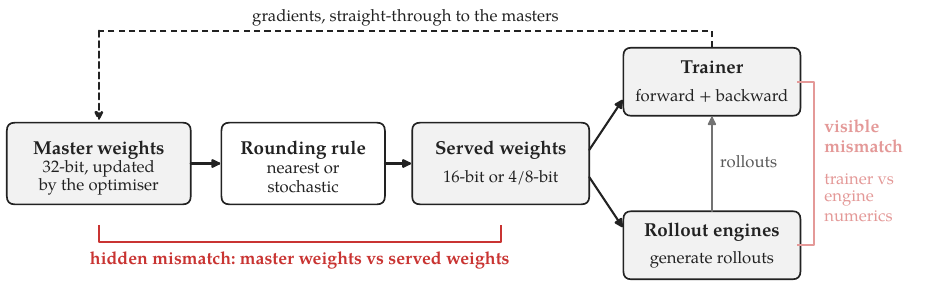}
\caption{The three sets of weights in RL post-training and the two mismatches. A rounding rule maps the 32-bit master
weights to the served weights that both the trainer and the rollout engines use. Gradients reach the masters
straight-through.}
\label{fig:weights}
\end{figure}

\paragraph{Three sets of weights.} RL post-training typically holds three sets of weights
(Figure~\ref{fig:weights}): the 32-bit \emph{master weights} $\theta$ that the optimiser updates, the \emph{trainer
weights} of the trainer's forward and backward passes, and the \emph{inference weights} of the rollout engines. Together,
the last two are the \emph{served weights}. After each optimiser update, a \emph{weight sync} rounds the masters to the
served weights and sends them to the rollout engines.

\paragraph{Rounding rules.} Let $x$ lie between neighbouring grid magnitudes $g_- \le |x| < g_+$, and let
$f = (|x| - g_-)/(g_+ - g_-)$. \emph{Round-to-nearest} (RN) and \emph{stochastic rounding} (SR) with threshold
$u \in [0,1)$ are
\begin{equation}\label{eq:rounding}
\begin{aligned}
\mathrm{RN}(x)   &= \operatorname{sign}(x)\,\bigl(g_- + \mathbf{1}[f > \tfrac12]\,(g_+ - g_-)\bigr),\\
\mathrm{SR}_u(x) &= \operatorname{sign}(x)\,\bigl(g_- + \mathbf{1}[f > u]\,(g_+ - g_-)\bigr).
\end{aligned}
\end{equation}
For $u \sim \mathcal{U}[0,1)$, stochastic rounding is unbiased, $\mathbb{E}_u[\mathrm{SR}_u(x)] = x$. A \emph{fresh draw}
uses a new threshold for each weight at every weight sync. A \emph{fixed threshold} draws $u_i$ once per weight and
keeps it. The served value is then a deterministic, non-decreasing function of the master, and it is unbiased over the draw.
Gradients reach the masters through the \emph{straight-through estimator},
$\nabla_\theta \mathcal{L} \approx \nabla_{w} \mathcal{L}$, where $w$ are the served weights.

\subsection{Hidden and visible mismatch}

We adopt the terms of \citet{gao2026bf16}: visible and hidden mismatch, dead zone and export. The \emph{visible mismatch} is the usual
training-inference mismatch, between trainer and inference numerics; importance weights, per token \citep{yao2025offpolicy}
or per sequence \citep{zheng2025gspo}, partly correct it. The \emph{hidden mismatch} lies between the master weights and the served
weights. A released low-precision model has no higher-precision copy, so its masters are
decoded from the release and start exactly on grid points. Let the optimiser move a weight from $\theta^{(0)}$ to $\theta^{(t)}$ in $t$ updates, a displacement of
$\delta^{(t)} = \theta^{(t)} - \theta^{(0)}$. Under nearest rounding, the weight is served unchanged while
\begin{equation}\label{eq:deadzone}
|\delta^{(t)}| < \tfrac12\, g_{\mathrm{dir}},
\end{equation}
with $g_{\mathrm{dir}}$ the grid step in the direction of the move. Updates inside this ``dead zone'' change the
masters but not the served weights.

The visible mismatch is a separate concern whose causes and fixes are widely studied. Trainer and engines run different kernels,
and often different formats, for example FP8 rollouts with a 16-bit trainer \citep{verlfp8,qiu2026fp8rl}, so the
engines' token probabilities differ from the trainer's. Proposed fixes reweight or mask tokens by the trainer-engine
probability ratio \citep{yao2025offpolicy,lingteam2025ring1t}, change the training precision \citep{qi2025fp16},
align the numerics of the two sides \citep{zhang2025deterministic,cursor2026composer2,hu2026reinforcezero}, or make the off-policy update
itself more stable, as score centering does \citep{marek2026scorecentering}, which our runs use. In our setting
trainer and engines use the same rounded weights, so their formats match. The visible mismatch that remains comes from
kernels and from the engines' activation and cache quantisation. Asynchronous RL adds a second source of off-policy
tokens: rollouts are generated by served weights from earlier updates. The same importance weights and score centering account for this lag.

%% file: sections/method.tex
\subsection{Existing approaches}

Public approaches to post-training released low-precision models do not update the released codes: they
train adapters on the frozen quantised base \citep{qlora,huang2025qerl}, decode to 16-bit and round back to nearest
\citep{automodeldocs}, or add quantisation-aware training after an upcast
\citep{nvidia2025qat,lmsys2025gptoss}. Vendors that post-train in 4-bit keep FP32 master weights with a straight-through
estimator \citep{deepseek2026v4} and quantise rollout and training alike \citep{kimi2026k3,deepseek2026v4}, without
stating how the master weights are rounded to 4 bits. Common open-source RL fine-tuning libraries round to nearest \citep{gao2026bf16}.

\subsection{Method}\label{sec:method}

The method changes only the rule that rounds the master weights to the served weights. Objective,
optimiser, learning rate and data are unchanged. Before training, a threshold $u_i$ is drawn once per weight from a
\emph{threshold seed}. At every weight sync the served weights are $\mathrm{SR}_u(\theta)$ (Eq.~\ref{eq:rounding}), so a
master on a grid value keeps that value.

Every master is first rounded stochastically to BF16. For the weights that the release stores in BF16 (all trained
weights except the routed experts), this is the served value. The routed expert weights are then encoded from that
BF16 value to their release format, NVFP4 or MXFP8, with a second stochastic rounding that uses an independent set of
thresholds and the release's per-tensor scales (Appendix~\ref{app:formats}). Since both roundings are unbiased, an
expert's served value still equals its master in expectation, for fixed scales.

The loss is computed on the served weights $w$ that trainer and engines share, and its
gradient is applied to the masters.
The output is the last $w$, a release-format model with no conversion step. Rounding adds work only at the weight sync.

Stochastic rounding can also be applied only once, at the end. In this \emph{export-only} variant, training uses
any rule (here nearest), and the master weights of a checkpoint are rounded stochastically once to produce the model
that is evaluated and released. An \emph{export} is such a conversion of master weights into a servable
model.
Section~\ref{sec:export} compares the two variants.

%% file: sections/setup.tex
\section{Experimental set-up}\label{sec:setup}

\begin{table}[!b]
\centering\small
\begin{tabularx}{\linewidth}{@{}llX@{}}
\toprule
Arm & Served weights & Rounding of the master weights \\
\midrule
\armA{} & BF16 & nearest (baseline) \\
\armAp{} & BF16 & stochastic, fixed threshold \\
\armB{} & release format & nearest \\
\armD{} & release format & stochastic, fixed threshold (the method) \\
\midrule
\end{tabularx}\par\nointerlineskip
\scriptsize
\begin{tabularx}{\linewidth}{@{}lX@{}}
\multicolumn{2}{@{}l}{\emph{Shared settings}} \\
Algorithm & asynchronous REINFORCE with per-token importance weights, a group-mean baseline, token-level loss and score centering \citep{marek2026scorecentering} \\
Stabilisers & no standard-deviation normalisation \citep{liu2025drgrpo}; zero-signal groups dropped \citep{yu2025dapo}; routing replay \citep{ma2025routingreplay}; at most 4 updates stale; no KL penalty (Appendix~\ref{app:training}) \\
Batch & 32 tasks $\times$ 8 rollouts per update \\
Trajectories & multi-turn terminal sessions of \trajRange{} tokens on average \\
Optimiser & AdamW, learning rate 1e-6 constant, $\beta = (0.9, 0.98)$, weight decay 0.1 \\
Length & 250 updates \\
Tasks & 952 training tasks; 100 held-out tasks, 16 rollouts each per evaluation \\
\bottomrule
\end{tabularx}
\caption{Arms and shared settings.}
\label{tab:setup}
\end{table}

We post-train Inkling~2~Mini, a looped 26B-parameter mixture-of-experts model (5.4B active; its middle 12 layers run
three times with shared weights) whose routed experts are released
in NVFP4 (layers 0--19, \nNVFPvalues{} values) and MXFP8 (layers 20--23) \citep{inklingmodelcard}. The tasks are agentic terminal
tasks from a subset of TMax \citep{ivison2026tmax}, which a verifier scores in a sandboxed terminal. From this subset we
keep the tasks the untrained model solves in 1 to 7 of 8 rollouts, so that each group of rollouts carries a learning
signal. This leaves 952 tasks for training and 100 held out. The verifier's reward is binary on these tasks.

Four arms differ in the format of the served weights and the rounding rule (Table~\ref{tab:setup}). Arm names combine the two: the format first, BF16 or FP4 for the release format (NVFP4 experts, MXFP8 experts in the last four layers, BF16
elsewhere), then the rounding rule, RN or SR. \armA{} is the baseline: most full fine-tuning recipes for
such models use its rule. We also tested drawing a fresh threshold at every sync instead of a fixed one; it makes no
measurable difference (Appendix~\ref{app:freshdraw}). Where an arm was trained twice, with a different data order (and, for stochastic rounding, different rounding
thresholds), figures and tables average the two runs.
All arms share start, code and untuned default settings for RL post-training
\citep{shao2024deepseekmath,yu2025dapo}. The first runs of all arms see the tasks in the same order. Each training run uses two 8-GPU B300 nodes, one for the trainer and one for
the rollout engines. Appendix~\ref{app:training} gives the task selection and all settings.
\paragraph{Evaluation.} We run each saved model 16 times on each of the 100 held-out tasks and score it by its mean
reward, averaged per task and then over tasks (mean@16). Its \emph{gain} is this score minus the base model's, in points
(0.01 of reward), paired over tasks. The base is the untrained model, served in the same format as the arm. Every $\pm$ and error bar in the paper is one standard error over the 100 tasks, paired over tasks; it does not include
run-to-run variation.
\emph{As served} means the model the engines held, rounded with the arm's own rule. Appendix~\ref{app:evaluation}
gives the evaluation protocol.

%% file: sections/results.tex
\section{Results}\label{sec:results}

\subsection{Nearest rounding freezes the 4-bit weights}\label{sec:freeze}

\textbf{With nearest rounding in the release format (arm \armB{}), not one of the {\boldmath\nNVFPvalues{}} NVFP4 codes differs from
the release after 250 updates.} The dead zone is total: at step 250 no 4-bit master has moved even a fifth of the way to a rounding boundary
(Eq.~\ref{eq:deadzone}). \armB{} still gains (Figure~\ref{fig:served}), presumably through the 8-bit values and dense 16-bit weights that training does change
(\mxfpShareB{} and \denseShareB{} of them at step 250).

\subsection{Release-format training with stochastic rounding matches 16-bit training}\label{sec:match}

\begin{figure}[t]
\centering
\begin{minipage}[t]{0.49\linewidth}\centering
\includegraphics[width=\linewidth]{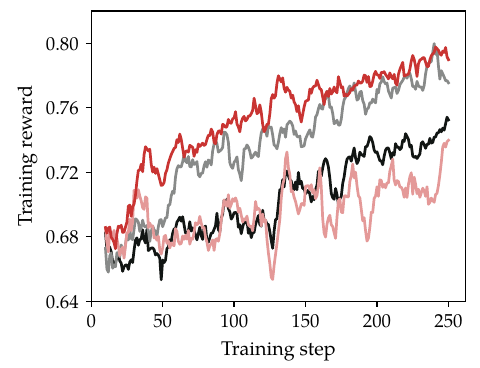}
\end{minipage}\hfill
\begin{minipage}[t]{0.49\linewidth}\centering
\includegraphics[width=\linewidth]{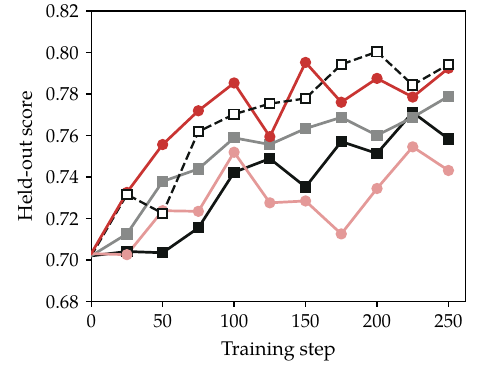}
\end{minipage}

\vspace{0.4em}
{\small
\begin{adjustbox}{max width=\linewidth}
\begin{tabular}{@{}lccccc@{}}
\toprule
 & \textcolor{colA}{$\blacksquare$}~\armA{} & \textcolor{colA}{$\square$}~\armA{} masters, stochastic cast & \textcolor{colAp}{$\blacksquare$}~\armAp{} & \textcolor{colB}{$\bullet$}~\armB{} & \textcolor{colD}{$\bullet$}~\armD{} \\
\midrule
Served & BF16 & BF16 & BF16 & FP4 & FP4 \\
Rounding & nearest & stochastic, after training & stochastic & nearest & stochastic \\
\bottomrule
\end{tabular}
\end{adjustbox}}
\caption{\textbf{Trained and served in the release format, \armD{} keeps pace with the best 16-bit baseline export
(dashed), while \armB{}, whose 4-bit weights never move, falls behind.} Left: training reward, smoothed over the last 10 steps. Right: held-out score of each arm as served (dashed: \armA{}'s stochastic BF16 cast), by training step. With error bars: Figure~\ref{fig:servedall} in the appendix;
all values: Appendix~\ref{app:arms}.}
\label{fig:served}
\end{figure}

\textbf{Release-format training with stochastic rounding (\armD{}) matches the best 16-bit baseline export.} This export is \armA{}'s
master weights cast stochastically to BF16 at the end (dashed in Figure~\ref{fig:served}). Over the whole run the two
track each other closely, and neither is clearly ahead (Appendix~\ref{app:arms}). The two training runs of each, with
different data orders, agree within noise.

Trained with stochastic rounding throughout, the 16-bit model (\armAp{})
scores slightly below the baseline's final stochastic cast, although its training reward is above the baseline's
throughout (Figure~\ref{fig:served}, left). We hypothesise that nearest rounding acts as an implicit regulariser during
training: its lag makes the served policy, and with it the rollout distribution, change more slowly from one
update to the next, somewhat like a trust region. \citet{gao2026bf16} also interpret the lag of nearest rounding as a regulariser. We discuss this further in Section~\ref{sec:discussion}, together with an explicit regulariser that could take
the place of the lag.

As served, both stochastic arms stay ahead of the baseline.
\armB{}, whose 4-bit weights never move, is slightly behind the baseline on average (Appendix~\ref{app:arms}).

\subsection{Stochastic export preserves what the master weights learned, whatever rule training used}\label{sec:export}

\begin{table}[t]
\centering\small
\begin{tabular}{@{}lccc@{}}
\toprule
Master weights & Stochastic & Nearest & Difference \\
\midrule
\multicolumn{4}{@{}l}{\emph{Rounded to the release format}} \\
\armA{} & \exArelS & \exArelN & \exArelD \\
\armAp{} & \exApS & \exApN & \exApD \\
\armB{} & \exBS & \exBN & \exBD \\
\armD{} & \exDS & \exDN & \exDD \\
\midrule
\multicolumn{4}{@{}l}{\emph{Rounded to BF16, all weights}} \\
\armA{} & \exAbfS & \exAbfN & \exAbfD \\
\armAp{} & \exApbfS & \exApbfN & \exApbfD \\
\bottomrule
\end{tabular}
\caption{\textbf{Rounded stochastically, the same master weights score higher than rounded to nearest, for every
arm and format evaluated.} The same master weights rounded two ways, averaged over every 50th step from 50
to 250 (gain over the base; the last column is the paired difference). Per-step values in Appendix~\ref{app:sameweights}.}
\label{tab:exports}
\end{table}
\textbf{The same master weights score higher rounded stochastically than to nearest} (Table~\ref{tab:exports}): for
every arm and format evaluated, the nearest export keeps only part of the gain. \textbf{In none of the 47 comparisons
of a stochastic and a nearest export of the same weights, across arms, steps, formats and training runs, did the nearest one score
higher} (Appendix~\ref{app:sameweights}). The same holds in 16-bit serving,
where a stochastic BF16 cast of the baseline's weights beats the nearest cast the run served.

Within our 250 updates, nearest training with a single stochastic rounding at the end largely caught up
with stochastic rounding at every update. In the release format, the stochastic export of \armB{}'s master weights
scores slightly below \armD{} as served. In 16-bit, \armA{}'s stochastic cast scores slightly higher than \armAp{}
(Appendix~\ref{app:sameweights}). This slight trend in 16-bit is consistent with a soft, regularising lag of nearest rounding
(Section~\ref{sec:match}): the served weights follow the masters, only more slowly. In 4-bit there is no such middle
ground: the 4-bit weights freeze completely, and the rollout model improves only through its 8-bit and 16-bit
weights (Section~\ref{sec:freeze}).

\paragraph{Independent rounding draws score the same within noise.} Three pairs of exports of the
same master weights, rounded with different, independently drawn thresholds, are no further apart than two
evaluations of one model (Appendix~\ref{app:draws}).

\subsection{The gain follows the learned direction}\label{sec:controls}

\afterpage{%
\begin{table}[t]
\centering\small
\begin{tabular}{@{}lcc@{}}
\toprule
& \armA{} & \armD{} \\
\midrule
Random-sign export & \ctrlA & \ctrlD \\
Real $-$ random-sign export & \realCtrlA & \realCtrlD \\
Reversed export & \mirrorS{} & \mirrorD \\
\bottomrule
\end{tabular}
\caption{Exports of the step-150 master weights with the learned update altered (gain over the base). Exports are rounded to the
grids of the release format.}
\label{tab:controls}
\end{table}
}

\textbf{The gain comes from the learned update, not from rounding noise.} Write the step-150 master weights as
$\theta^{(150)} = \theta^{(0)} + \delta$, the starting weights plus the learned update. The real export rounds
$\theta^{(150)}$ stochastically. Two alternative exports change only the update before rounding. We apply both to the masters of \armD{} and of
\armA{}. The \emph{random-sign export} serves $\theta^{(0)} + s \odot |\delta|$,
with a random sign $s_i = \pm 1$ per weight: every weight moves by as much as in the real export, but in a random
direction. The \emph{reversed export} serves $\theta^{(0)} - \delta$. The random-sign exports gain almost nothing over
the base, far less than the real exports (Table~\ref{tab:controls}). Their random directions largely cancel, so they
barely move the policy: their KL to the base is 0.0003--0.0004 nats per token, about 5\% of the real exports' 0.0062--0.0068.
Both are measured in the serving engines on tokens the released model sampled on held-out contexts. Only the learned direction moves the policy coherently. The reversed export, which moves
the policy far more than the random signs do (0.0044), loses about as much held-out score as the real update gains.

%% file: sections/analysis.tex
\subsection{Measuring the hidden mismatch}\label{sec:masters}
\label{sec:analysis}

\textbf{A nearest export of the trained master weights (step 150) stays \shANsixteen{} (16-bit) to \shANfour{} (4-bit) as
far from them as the untrained model is} (Table~\ref{tab:masters}). Here $M$ are the step-150 masters of
arms \armA{} and \armD{}, and $X$ is an export of them. The distance of $X$ from $M$ is the exact per-token $\mathrm{KL}(\pi_{M}\,\|\,\pi_{X})$ between the policies $\pi_M$ and $\pi_X$ they define, over
the full vocabulary. We compute it in the trainer's forward pass with
32-bit computation on held-out contexts (Appendix~\ref{app:masters}).

\begin{table}[t]
\centering\small
\begin{tabular}{@{}lcccc@{}}
\toprule
& \multicolumn{2}{c}{\armA{}} & \multicolumn{2}{c}{\armD{}} \\
\cmidrule(lr){2-3}\cmidrule(lr){4-5}
Export $X$ & KL & share & KL & share \\
\midrule
Untrained model & \klAU & 100\% & \klDU & 100\% \\
Nearest, 4-bit & \klANfour & \shANfour & \klDNfour & \shDNfour \\
Nearest, 16-bit & \klANsixteen & \shANsixteen & \klDNsixteen & \shDNsixteen \\
Stochastic, 4-bit & \klASfour & \shASfour & \klDSfour & \shDSfour \\
Stochastic, 16-bit, all weights & \klASsixteen & \shASsixteen & \klDSsixteen & \shDSsixteen \\
\bottomrule
\end{tabular}
\caption{Distance of each export $X$ of the step-150 master weights $M$ from the masters, $\mathrm{KL}(\pi_{M}\,\|\,\pi_{X})$ in
nats per token, and as a share of the untrained model's distance. Both arms: the same 100 held-out contexts, one per
task (Appendix~\ref{app:masters}). Standard errors are at most about 4\% of each value.}
\label{tab:masters}
\end{table}

\begin{figure}[t]
\centering
\includegraphics[width=\linewidth]{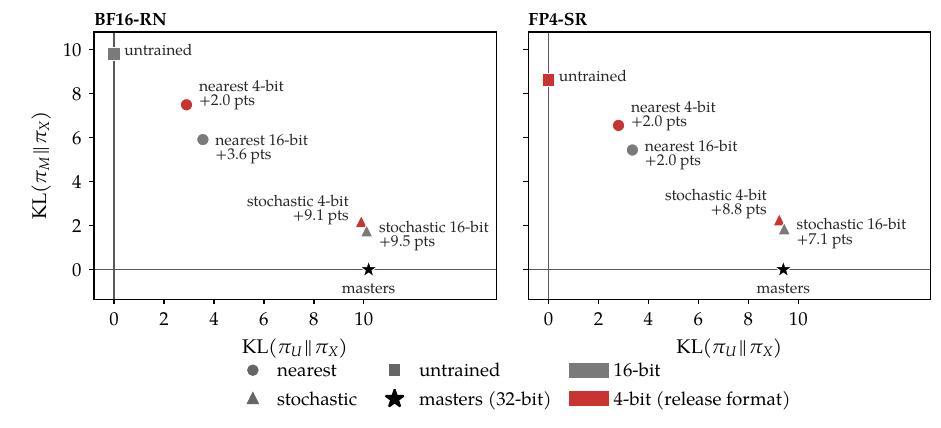}
\caption{Exports $X$ of the step-150 master weights $M$ of two arms, with their held-out gains over the base. The gains are from the first training run, whose master weights were measured. Horizontal axis: distance from untrained
model $U$; vertical axis: distance from trained masters; KL in $10^{-3}$ nats per token on 100 held-out contexts.}
\label{fig:masters}
\end{figure}

The two arms agree closely. Table~\ref{tab:masters} measures each export from the trained masters. Measured instead
from the untrained model (Figure~\ref{fig:masters}, horizontal axis), the stochastic exports are as far away as the
masters themselves (97--100\% of their distance), while the nearest 16-bit cast gets only about a third of the way. So
stochastic rounding keeps close to the whole update, while nearest rounding holds most of it back. KL is not a linear scale, but the held-out scores follow the same order
(Table~\ref{tab:exports}; Figure~\ref{fig:masters}).

\subsection{Efficiency}\label{sec:efficiency}

\textbf{Training in the release format makes the rollout engines lighter and faster.} Its weights take \memRelease{}
per engine against \memBF{} for the BF16 conversion (\memRatio$\times$ less), which leaves more of each GPU for the KV
cache, and an engine decodes \decodeRel{} tokens/s per request against \decodeBF{}, about twice as fast. The freed memory would let an engine hold more sessions at once.

%% file: sections/related.tex
\section{Related work}\label{sec:related}

\paragraph{Stochastic rounding.} Stochastic rounding is a classic remedy for limited precision
\citep{hoehfeld,gupta2015limited}: nearest rounding cancels small updates \citep{zamirai2020bf16}, and master weights are
the usual alternative \citep{micikevicius2018mixed}. In LLM pretraining, BF16 weights with stochastic rounding outperform
BF16--FP32 mixed precision \citep{ozkara2025sr}. Most per-step updates are invisible after a BF16 cast
\citep{miahi2026sparsity}. In multi-teacher on-policy distillation, about 97\% of the FP32 master weights change during
training but only 7--11\% of their BF16 casts \citep{zhu2026mopd}. In RL, stochastic rounding of BF16 weights closes a BF16--FP16 convergence gap
\citep{nazemi2026closing}, and on FP8 grids a threshold drawn once per weight beat fresh draws when the sampler lags one export behind
\citep{wang2026drawonce}.

\paragraph{Low-precision training.} Research papers pretrain
language models of up to 12B parameters with 4-bit forward and backward passes
\citep{chen2025tetrajetv2,panferov2026quartet2,chmiel2025fp4allway,nvidia2025nvfp4pretrain}. Low-precision RL with higher-precision master
weights is established \citep{verlfp8,qiu2026fp8rl,xi2026jetrl,humans2026fourbitter}.

\paragraph{Nearest rounding after a small update.} Re-quantising a fine-tuned model to nearest can erase the
fine-tune: 4-bit quantisation restores most of the knowledge removed by unlearning \citep{zhang2025unlearnquant}. When a
trained network is quantised once, by contrast, a random rounding sample is on average no better than nearest
\citep[Table~1]{nagel2020adaround}.

\paragraph{Objections.} An unbiased quantiser is not sufficient in RL: its noise must be small enough not to degrade
the policy gradient \citep{humans2026fourbitter}.
Stochastic rounding of forward tensors hurt NVFP4 pretraining \citep{nvidia2025nvfp4pretrain}. The controls (Section~\ref{sec:controls}) and the distance measurement
(Section~\ref{sec:masters}) address these objections.

\paragraph{Concurrent work.} \citet{gao2026bf16} independently identify the hidden mismatch for 16-bit
serving, on dense models of up to 4B parameters and a small mixture-of-experts model, and propose unbiased rounding with the loss computed on the served copy. Our 16-bit results mostly agree with theirs, at larger scale
(Section~\ref{sec:export}).

%% file: sections/discussion.tex
\section{Discussion}\label{sec:discussion}

\paragraph{Hidden gains.} In our release-format run with nearest rounding and the loss on the served weights (\armB{}), the
served model improves far less than its master weights: a stochastic export of the same weights gains several points more
(Table~\ref{tab:exports}). Someone training this way would conclude that the model improves far less than it
actually does: much of the learning is there, but invisible in their evaluations.

\paragraph{Rounding during training or at export.} Within our 250 updates, the master weights of nearest training, rounded
stochastically at the end, largely caught up with those of stochastic training (Section~\ref{sec:export}). What the
training rule changes is the served model along the way: with stochastic rounding it improves from the first updates,
while with nearest rounding the 16-bit model barely moves for 50 updates and its 4-bit weights do not move at all. This
may matter over longer runs. Groups solved in every rollout carry no signal and are dropped by dynamic sampling \citep{yu2025dapo}, so a rollout model that
improves early moves the updates on to harder tasks; such groups grow in \armD{} and stay flat in \armB{} through update
150 (Appendix~\ref{app:training}).

\paragraph{The lag of nearest rounding as a regulariser.} Nearest rounding has a possibly useful side as well. While a
weight's served value does not change, the updates it receives accumulate in its master until it crosses a rounding
boundary. The served weights then move in fewer, larger
steps, so the served policy, and with it the distribution of rollouts, changes more slowly from one update to the next,
much as PPO takes several optimiser steps on the rollouts of one policy and trust-region methods bound each update
\citep{schulman2015trpo,schulman2017ppo}; \citet{gao2026bf16} also interpret the lag as a regulariser. How strong the lag is
depends on the grid step. In 16-bit, a nearest export covers only about a third of the masters' distance from the
untrained model (Section~\ref{sec:masters}). This partial lag may help, as our 16-bit pair suggests. In 4-bit, the
4-bit weights freeze completely (Section~\ref{sec:freeze}). Stochastic rounding removes the lag in both formats
(Section~\ref{sec:masters}). What the coarse 4-bit grid adds
instead is rounding noise, which may itself act as a regulariser. We have not studied this in depth. Where regularisation
helps, an explicit one, for example a KL penalty towards a slowly moving average of the policy, could take the place
of the lag while the served model still follows the masters. Alternatively, a mix of the two rules would make the lag tunable.
At each sync, a random fraction $p$ of the weights would be rounded stochastically and the rest to nearest. While updates
stay below half a grid step, the served weights would then follow on average about a fraction $p$ of the masters' displacement. The lag would range from none at $p = 1$
to the full lag of nearest rounding at $p = 0$.

%% file: sections/conclusion.tex
\section{Conclusion}\label{sec:conclusion}

A model released in a low-precision format, such as one with 4-bit and 8-bit experts, can be post-trained with RL end
to end in that format. The change it needs is stochastic rounding of the master weights to the served weights. For the model that is shipped, stochastic rounding is clearly
the better choice: in our comparisons, no nearest export of the same weights scored higher. During training, stochastic rounding lets
the rollout policy follow the masters, whereas with round-to-nearest the 4-bit weights do not move at all. In our runs, the
release-format model trained with stochastic rounding matches 16-bit training with a final stochastic cast, on rollout engines with
\memRatio{} times less weight memory. It remains open whether, in every format, rounding stochastically during training also pays off over nearest
training with a final stochastic export (Section~\ref{sec:discussion}). The standard
16-bit recipe has the same problem in a milder form, and a final stochastic cast removes it.

\paragraph{Future directions.} The direction we find most interesting is studying the regularising effect of
nearest rounding's lag. In 16-bit, nearest training with a final stochastic cast tended to score slightly above stochastic
rounding throughout. Unlike the
widely studied mismatch between trainer and engine numerics, the hidden mismatch and its lag remain largely
unexplored. Beyond that, our results come from one model and one family of agentic tasks. The natural next step is to test the method on other models,
task distributions and formats, and over the
longer update horizons of production RL. Our trainer computes the loss on the served low-precision weights, but decodes them to BF16 for its matrix multiplications, keeps activations and gradients in BF16, and keeps master weights and optimiser state in FP32. Running the forward and backward passes themselves in the release formats is left to future work. The choice of rounding rule is not specific to RL: in preliminary supervised
fine-tuning experiments on the same model, stochastic rounding also showed benefits, which remain to be studied in more
detail.

%% file: sections/appendix_formats.tex
\section{Formats and rounding, in detail}\label{app:formats}

\paragraph{Block-scaled formats.} A block-scaled format stores each value as a short floating-point code times a
shared scale. For a tensor $x$ split into blocks $b$,
\begin{equation}\label{eq:quant}
Q(x)_i = s_t \, s_b \; R\!\left(\frac{x_i}{s_t\, s_b}\right), \qquad i \in b,
\end{equation}
where $R$ rounds to the element grid $\mathcal{G}$, and $s_b$ and $s_t$ are block and tensor scales. NVFP4 uses E2M1
elements with magnitudes $\mathcal{G} = \{0, 0.5, 1, 1.5, 2, 3, 4, 6\}$, an E4M3 scale per block of 16 values and an
FP32 scale per tensor \citep{nvidia2025nvfp4blog}. MXFP8 uses E4M3 elements and a power-of-two (E8M0) scale per block
\citep{rouhani2023mx}.

\begin{itemize}
\item \textbf{NVFP4 grid.} Gaps between magnitudes are 0.5 below 2, 1 between 2 and 4, and 2 between 4 and 6. At codes 2
and 4 the inward gap is half the outward one; the top code 6 has no outward neighbour, and code 0 only an outward one.
Every NVFP4 block's maximum sits at the top code, and 11.2\% of NVFP4 weights are at the top code. Blocks are $[1, 16]$.
\item \textbf{MXFP8.} E4M3 values with E8M0 block scales; the release was quantised with $[32, 32]$ tiles (scales stored per row), and the
encoder re-encodes in $1\times32$ blocks with the scale rounded up to a power of two, which reproduces unchanged weights
exactly.
\item \textbf{Release.} 26.4B parameters, 5.4B active; 8 of 128 experts per token, no shared experts; the middle 12
layers run three times with shared weights; NVFP4 experts in layers 0--19, MXFP8 in 20--23; attention, embeddings,
unembedding and vision encoder in BF16, and a few FP32 tensors \citep{inklingmodelcard}.
\item \textbf{Encode.} FP32 master $\to$ stochastic BF16 cast $\to$ expert encode, with each expert's release scale (FP32)
held fixed; block scales are recomputed at every encode. NVFP4 block scales never changed in any export we counted;
MXFP8 block scales may change.
\item \textbf{Thresholds.} $u_i \in [0,1)$ at 24-bit resolution, from a stateless hash of (seed, tensor name, expert
index, position) for the fixed threshold. For fresh draws, the hash key also includes the draw number, which is the number of applied optimiser steps.
Draw 0 equals the fixed-threshold set. The BF16 cast and the expert encode use independent
thresholds. A value rounds outward (in magnitude) if $f > u_i$ (strict), so a value on a grid point keeps its code. Under
the fixed threshold an outward flip needs $u_i < |\delta|/g_\text{out}$ and an inward one $u_i \ge 1 - |\delta|/g_\text{in}$ ($g_\text{out}$, $g_\text{in}$: the gaps to the outward and
inward neighbour).
\item \textbf{Where the rule applies.} In \armD{} and \armC{}, the rule applies to the BF16 cast of all trained BF16 weights and to the expert
encode. \armC{} is as \armD{}, but with a fresh threshold at every weight sync (Appendix~\ref{app:freshdraw}). In \armAp{}, the rule applies to the BF16 cast of all trained BF16 weights. Stochastic exports of the other arms' master weights use
\armD{}'s configuration with threshold seed 1 unless stated.
\item \textbf{Controls.} Random-sign export: $\theta^{(0)} + s_i|\delta_i|$ with $s_i$ a random sign per element of every
floating-point tensor (two sign seeds), followed by the same export. Reversed export: $\theta^{(0)} - \delta$, same
export.
\end{itemize}

%% file: sections/appendix_training.tex
\section{Training details}\label{app:training}

\begin{center}\small
\begin{tabular}{@{}lp{0.72\linewidth}@{}}
\toprule
Setting & Value \\
\midrule
Learning rate & 1e-6, constant, no warm-up \\
Optimiser & AdamW, $\beta = (0.9, 0.98)$, weight decay 0.1, FP32 master weights \\
Updates & 250 (\armC{}: 150) \\
Batch & 32 task groups $\times$ 8 rollouts = 256 rollouts per update; one optimiser step per batch \\
Objective & score-centering policy loss \citep{marek2026scorecentering} with a group-mean advantage (no
standard-deviation normalisation, \citealp{liu2025drgrpo}); no PPO ratio clipping; KL and entropy coefficients 0 \\
Loss & per token $-A\,(w\log\pi_T(y) - \sum_j c_j\log\pi_T(j))$, $w = r\cdot\mathbf 1[0.5\le r\le 2]$,
$r = \pi_T(y)/q(y)$ (masked, not clipped); head term over the 32 candidates the engine records,
$c_j = p_j\mathbf 1[0.5 \le p_j/q_j \le 2] - \alpha p_j$, $\alpha = \mathbf 1[0.5\le r\le 2]$ \\
MoE routing & rollout routing replay (the trainer reuses the experts the engine chose) \citep{ma2025routingreplay};
router weights frozen \\
Asynchrony & up to 512 concurrent sessions; groups whose oldest token is more than 4 versions old are dropped, as are
zero-signal groups (all solved or all failed) \\
Engines & release-format engines use an MXFP8 KV cache \\
Sampling & temperature 1.0, top-p 1.0, top-k off; at most 32,768 response tokens; trained sequence length 65,536 tokens \\
Hardware & 16 B300 GPUs on two nodes per arm: 8 trainer GPUs and 8 single-GPU rollout engines \\
Seeds & the second runs of \armA{}, \armAp{} and \armD{} use a new data order, those of \armAp{} and \armD{} also
new rounding thresholds \\
\bottomrule
\end{tabular}
\end{center}

\paragraph{Task selection.} Before training, the untrained model ran 8 rollouts of each candidate task, a subset of
TMax, with the training harness. We kept the tasks it solved in 1 to 7 of the 8 rollouts, so that every group carries a
learning signal, and dropped a small number of tasks with a shortcut to the reference
solution or built on a named open-source package. Of the 1,052 remaining tasks, 100 are held out, drawn in proportion
to TMax's nine task domains, and 952 are used for training. Held-out and training tasks share no environment.

\paragraph{Training reward and solved groups.} Table~\ref{tab:trainreward} gives the mean training reward and the
number of fully solved groups, which are dropped for lack of signal. The count depends on the success of the rollout
policy on the training sequence: it rises when the model that generates the rollouts improves.

\begin{table}[ht]
\centering\small
\begin{tabular}{@{}lccccc@{}}
\toprule
Arm & 1--25 & 51--75 & 126--150 & 176--200 & 226--250 \\
\midrule
\multicolumn{6}{@{}l}{\emph{Training reward}} \\
\armA{} & 0.671 & 0.686 & 0.710 & 0.731 & 0.744 \\
\armAp{} & 0.673 & 0.722 & 0.746 & 0.769 & 0.786 \\
\armB{} & 0.681 & 0.681 & 0.706 & 0.705 & 0.722 \\
\armC{} & 0.701 & 0.729 & 0.758 &  &  \\
\armD{} & 0.688 & 0.737 & 0.768 & 0.777 & 0.789 \\
\midrule
\multicolumn{6}{@{}l}{\emph{Fully solved groups dropped}} \\
\armA{} & 279 & 308 & 372 & 417 & 463 \\
\armAp{} & 288 & 393 & 506 & 566 & 676 \\
\armB{} & 299 & 298 & 315 & 305 & 354 \\
\armC{} & 330 & 410 & 536 &  &  \\
\armD{} & 307 & 432 & 550 & 564 & 628 \\
\bottomrule
\end{tabular}
\caption{Mean training reward and fully solved groups dropped, per window of 25 updates (five of the ten windows
shown). Where an arm was trained twice, the values average the two runs. \armC{} ran to step 150.}
\label{tab:trainreward}
\end{table}

%% file: sections/appendix_evaluation.tex
\section{Evaluation protocol and statistics}\label{app:evaluation}

\begin{itemize}
\item \textbf{Protocol.} Each evaluation runs one saved model on the 100 held-out tasks, 16 rollouts per task in a
fixed order (seed 1).
An evaluation is valid when the digest of the served model equals its export. BF16 evaluations were checked to load BF16 expert weights. One
evaluation takes about 1,600 rollouts and about one hour on one 8-GPU node.
\item \textbf{Held-out split.} 100 tasks with no environment overlap with the 952 training tasks. The base model's mean reward is about 0.70.
\item \textbf{Statistics.} Task mean $\bar r_t$ = mean of the scored rewards; score $= 100\cdot\frac1T\sum_t\bar
r_t$ over the $T$ tasks. Several evaluations of one model are pooled as the per-task mean of their task means. A contrast is
$d_t = 100\sum_i c_i\bar r^{(i)}_t$, with estimate $\bar d$ and standard error $\mathrm{sd}(d)/\sqrt T$; a difference of
gains is formed per task. The standard error does not include run-to-run variation of training. Intervals are
$\pm 1.96$ standard errors.
\item \textbf{Base evaluations.} The released model was evaluated three times and its BF16 conversion twice; gains of
release-format models are taken against the pooled evaluations of the released model, gains of BF16-served models
against those of the conversion.
\end{itemize}

%% file: sections/appendix_results.tex
\section{Further results}\label{app:results}

All gains are in points over the base, with one standard error over the 100 held-out tasks, paired over tasks
(Appendix~\ref{app:evaluation}).

\subsection{Arms compared as served}\label{app:arms}

\begin{figure}[!ht]
\centering
\begin{minipage}[c]{0.41\linewidth}\centering\small
\begin{adjustbox}{max width=\linewidth}
\begin{tabular}{@{}lll@{}}
\toprule
Arm & Served & Rounding \\
\midrule
\textcolor{colA}{$\blacksquare$}~\armA{} & BF16 & nearest \\
\textcolor{colA}{$\square$}~\quad masters, stochastic cast & BF16 & stochastic, after training \\
\textcolor{colAp}{$\blacksquare$}~\armAp{} & BF16 & stochastic \\
\textcolor{colB}{$\bullet$}~\armB{} & FP4 & nearest \\
\textcolor{colD}{$\bullet$}~\armD{} & FP4 & stochastic \\
\bottomrule
\end{tabular}
\end{adjustbox}
\end{minipage}\hfill
\begin{minipage}[c]{0.57\linewidth}
\includegraphics[width=\linewidth]
{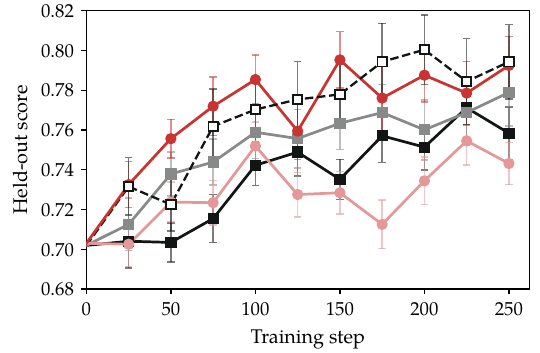}
\end{minipage}
\caption{The held-out panel of Figure~\ref{fig:served} with error bars (one standard error).
Dashed, hollow: the master weights of \armA{}, trained with nearest rounding, cast stochastically to BF16 after training.
Where an arm was trained twice, points evaluated in both runs show their average. Values in Table~\ref{tab:steps}.}
\label{fig:servedall}
\end{figure}

Table~\ref{tab:steps} gives the held-out gain of each arm as served, by training step, and
Figure~\ref{fig:servedall} shows the same values with error bars.

\begin{table}[!ht]
\centering\small
\begin{adjustbox}{max width=\linewidth}
\begin{tabular}{@{}lccccc@{}}
\toprule
Step & \armA{} & \armA{}, masters, & \armAp{} & \armB{} & \armD{} \\
 & & stochastic cast & & & \\
\midrule
25 & $+0.2 \pm 1.3$ & $+3.0 \pm 1.5$ & $+1.1 \pm 1.3$ & $-0.1 \pm 1.1$ & $+2.9 \pm 1.1$ \\
50 & $+0.1 \pm 1.0$ & $+2.1 \pm 1.3$ & $+3.6 \pm 1.1$ & $+2.1 \pm 1.0$ & $+5.3 \pm 1.0$ \\
75 & $+1.3 \pm 1.2$ & $+6.0 \pm 1.9$ & $+4.2 \pm 1.1$ & $+2.0 \pm 1.1$ & $+6.9 \pm 1.5$ \\
100 & $+4.0 \pm 1.0$ & $+6.8 \pm 1.6$ & $+5.7 \pm 1.3$ & $+4.9 \pm 1.2$ & $+8.2 \pm 1.2$ \\
125 & $+4.7 \pm 1.2$ & $+7.3 \pm 1.9$ & $+5.4 \pm 1.5$ & $+2.4 \pm 1.1$ & $+5.6 \pm 1.4$ \\
150 & $+3.3 \pm 1.0$ & $+7.6 \pm 1.5$ & $+6.1 \pm 1.3$ & $+2.5 \pm 1.1$ & $+9.2 \pm 1.4$ \\
175 & $+5.5 \pm 1.3$ & $+9.2 \pm 1.9$ & $+6.7 \pm 1.4$ & $+0.9 \pm 1.2$ & $+7.3 \pm 1.6$ \\
200 & $+4.9 \pm 1.1$ & $+9.8 \pm 1.7$ & $+5.8 \pm 1.5$ & $+3.1 \pm 1.2$ & $+8.4 \pm 1.3$ \\
225 & $+6.9 \pm 1.6$ & $+8.2 \pm 2.2$ & $+6.7 \pm 1.6$ & $+5.1 \pm 1.2$ & $+7.6 \pm 1.6$ \\
250 & $+5.6 \pm 1.3$ & $+9.2 \pm 1.9$ & $+7.7 \pm 1.7$ & $+4.0 \pm 1.1$ & $+8.9 \pm 1.5$ \\
\midrule
Average, 50--250 & $3.6 \pm 0.9$ & $7.1 \pm 1.5$ & $5.8 \pm 1.2$ & $3.3 \pm 0.7$ & $8.0 \pm 1.1$ \\
\bottomrule
\end{tabular}
\end{adjustbox}
\caption{Held-out gain of each arm as served, by training step (every 25th step). Masters, stochastic cast: \armA{}'s master weights cast stochastically to BF16 after training (dashed in
Figure~\ref{fig:served}). Where an arm was trained twice, the value averages the two runs per task. Average: per-task mean of the gains over steps 50, 100, 150, 200 and 250. Served in BF16: \armA{}, its stochastic cast and \armAp{}; the others in the release format.}
\label{tab:steps}
\end{table}

Table~\ref{tab:armcontrasts} gives the paired differences between arms; where an arm was trained twice, the runs are
averaged.

\begin{table}[!ht]
\centering\small
\begin{tabular}{@{}lc@{}}
\toprule
Contrast & Difference [95\% interval] \\
\midrule
\armD{} $-$ \armA{}'s masters cast stochastically to BF16, steps 50--250 & $+1.0 \pm 1.2$ [$-1.3$, $+3.4$] \\
\armA{}'s masters cast stochastically to BF16 $-$ \armAp{}, steps 50--250 & $+1.2 \pm 0.8$ [$-0.4$, $+2.8$] \\
\midrule
\armD{} $-$ \armAp{}, steps 50--250 & $+2.2 \pm 1.1$ [$0.0$, $+4.5$] \\
\armAp{} $-$ \armA{}, steps 50--250 & $+2.2 \pm 0.7$ [$+0.8$, $+3.6$] \\
\armD{} $-$ \armA{}, steps 50--250 & $+4.4 \pm 1.0$ [$+2.4$, $+6.4$] \\
\midrule
\armB{} $-$ \armA{} (nearest rounding), steps 50--250 & $-0.3 \pm 0.9$ [$-2.1$, $+1.6$] \\
\armD{} $-$ \armB{}, steps 50--250 & $+4.7 \pm 0.9$ [$+3.0$, $+6.4$] \\
\armC{} $-$ \armD{}, average of steps 75, 100, 150 & $-1.4 \pm 0.8$ [$-3.0$, $+0.1$] \\
\bottomrule
\end{tabular}
\caption{Paired differences of held-out gains between arms as served, per task ($\pm$ one standard error, and the 95\%
interval).}
\label{tab:armcontrasts}
\end{table}

\subsection{The same weights rounded two ways}\label{app:sameweights}

Table~\ref{tab:sameweights} gives, for each set of master weights and step, the gain of the stochastic export minus
that of the nearest one, paired per task; Table~\ref{tab:exports} averages them over steps. The difference is positive at every
step and for every arm.

\begin{table}[ht]
\centering\small
\begin{adjustbox}{max width=\linewidth}
\begin{tabular}{@{}lccccc@{}}
\toprule
Master weights & Step 50 & Step 100 & Step 150 & Step 200 & Step 250 \\
\midrule
\multicolumn{6}{@{}l}{\emph{Rounded to the release format}} \\
\armA{} & $+4.2 \pm 1.7$ & $+6.9 \pm 1.8$ & $+7.0 \pm 1.7$ & $+6.3 \pm 1.8$ & $+7.9 \pm 1.8$ \\
\armAp{} & $+0.6 \pm 1.5$ & $+4.8 \pm 1.6$ & $+5.6 \pm 1.6$ & $+2.4 \pm 1.7$ & $+4.5 \pm 1.6$ \\
\armB{} & $+0.7 \pm 1.6$ & $+3.6 \pm 1.7$ & $+4.7 \pm 1.8$ & $+4.8 \pm 1.8$ & $+3.6 \pm 2.0$ \\
\armD{} & $+3.3 \pm 1.1$ & $+6.8 \pm 1.3$ & $+6.2 \pm 1.1$ & $+6.2 \pm 1.3$ & $+6.0 \pm 1.4$ \\
\midrule
\multicolumn{6}{@{}l}{\emph{Rounded to BF16, all weights}} \\
\armA{} & $+1.9 \pm 1.3$ & $+2.8 \pm 1.2$ & $+4.3 \pm 1.3$ & $+4.9 \pm 1.2$ & $+3.4 \pm 1.1$ \\
\armAp{} & $+1.9 \pm 1.4$ & $+2.9 \pm 1.4$ & $+4.5 \pm 1.2$ & $+2.4 \pm 1.2$ & $+2.6 \pm 1.0$ \\
\armD{} & $+1.6 \pm 1.5$ & $+2.9 \pm 1.7$ & $+5.1 \pm 1.7$ & $+4.7 \pm 1.4$ & $+1.9 \pm 1.5$ \\
\bottomrule
\end{tabular}
\end{adjustbox}
\caption{Stochastic minus nearest export of the same master weights, held-out gain, paired per task. For \armB{}
and \armD{} in the release format and \armAp{} in BF16, one of the two exports is the model the run served.}
\label{tab:sameweights}
\end{table}

\paragraph{Stochastic export after nearest training.} \armD{} as served minus the stochastic export of \armB{}'s master
weights is $+2.5 \pm 1.2$, $-0.3 \pm 1.1$, $+1.9 \pm 1.5$, $+0.3 \pm 1.6$ and $+1.3 \pm 1.3$ at steps 50, 100, 150,
200 and 250, $+1.2 \pm 0.9$ on average. In BF16, the stochastic cast of \armA{}'s
masters scores $+1.2 \pm 0.8$ above \armAp{} over steps 50--250 (Table~\ref{tab:armcontrasts}). A stochastic 4-bit
export of \armAp{}'s step-150 masters, which \armAp{} served in BF16 during training, gains $+7.4 \pm 1.2$, within
noise of \armAp{} as served ($+6.1 \pm 1.3$).

\subsection{Randomness of the rounding draw}\label{app:draws}

\begin{center}\small
\begin{tabular}{@{}lc@{}}
\toprule
Pair (same master weights) & Difference \\
\midrule
\armA{}, step 150, stochastic export: threshold seed 2 $-$ seed 1 & $-0.4 \pm 1.0$ \\
\armC{}, step 75: unseen fresh draw $-$ served draw & $+0.9 \pm 1.3$ \\
\armC{}, step 150: unseen fresh draw $-$ served draw & $+0.1 \pm 1.4$ \\
\armA{}, step 150: the same export evaluated twice & $+0.8 \pm 1.4$ \\
\bottomrule
\end{tabular}
\end{center}

\subsection{Fixed threshold versus fresh draw}\label{app:freshdraw}

\armC{} rounds stochastically to the release format like \armD{}, but draws a fresh threshold for every weight at every
sync. It ran to step 150. As served it gains \gCHundred{} at step 100 and \gCOneFifty{} at step 150, within noise of
\armD{}: \armC{} $-$ \armD{} as served is $-2.2 \pm 1.3$ at step 75, $-0.7 \pm 1.1$ at 100 and $-1.4 \pm 1.2$ at 150,
and \diffCD{} over the three steps. The same weights rounded to nearest at step 150 gain \gCnOneFifty{}, $4.9 \pm 1.5$
less than as served, as for the fixed threshold. Independent draws of \armC{}'s weights score the same within noise
(Appendix~\ref{app:draws}).

    \subsection{Master-weight measurement}\label{app:masters}

The step-150 master weights $M$ of arms \armA{} and \armD{} and their exports were loaded into the trainer and scored
with 32-bit computation on 100 held-out contexts sampled by the base model, one per task. For each export $X$ we
compute the exact per-token KL over the full vocabulary, $\mathrm{KL}(\pi_{M}\,\|\,\pi_{X})$ and
$\mathrm{KL}(\pi_{U}\,\|\,\pi_{X})$, with $U$ the untrained model: for \armA{} the BF16 conversion of the release,
for \armD{} the release itself. Standard errors are by bootstrap over tasks.

\subsection{Serving cost}\label{app:efficiency}

Served in the release format, the model's weights occupy \memRelease{} per engine against \memBF{} for its BF16
conversion (\memRatio$\times$), as the inference engine reports at load. For a response of about 8.4k tokens, a BF16
engine decoded \decodeBF{} tokens/s per request and a release-format engine \decodeRel{}. We did not optimise the
trainer for the release formats: it decodes the weights to BF16 for its matrix multiplications, so its compute per
token was the same in every arm.

%% file: sections/appendix_mechanism.tex
\section{Mechanism}\label{app:mechanism}

We write $r = |\delta|/(g_\text{dir}/2)$ for a weight's displacement as a fraction of the distance to the nearest
rounding boundary in the direction of the move (Eq.~\ref{eq:deadzone}), and $\eta = $ 1e-6 for the learning rate.

\paragraph{How far the 4-bit masters move.} A weight's displacement after $T$ updates has a drift and a noise part,
$\delta^{(T)} \approx \eta(\kappa T + \sigma\sqrt T\xi)$, with $\kappa$ the mean normalised step, $\sigma$ its long-run
fluctuation and $\xi\sim\mathcal N(0,1)$. Nearest rounding transmits it only once $r > 1$. For Adam on zero-mean
gradients $\sigma \approx 1$, so pure noise would give $E|\delta^{(T)}| \approx \eta\sqrt{2T/\pi}$ (weight decay ignored); the mean $|\delta|$ of \armB{}'s NVFP4 masters at $T = 150$ is
$8.74\times10^{-6}$, 0.89 of that value, and its median and 99.9th percentile grow as $T^{0.39}$ and $T^{0.46}$ over steps 25--150, close to the $\sqrt T$ of
noise. The largest $r$ at step 150 is 0.0997 in \armB{} and 0.0977 in \armD{}; at step 250 it is 0.167 and 0.131, with a
median of 0.003 in both arms, and no NVFP4 value has crossed. Extrapolated, the first NVFP4 value
would cross at about step 1,500 if the largest displacement keeps growing linearly, as it did between steps 150 and
250, or at about step 10,000 if it grows as $T^{0.49}$ (its rate over steps 25--150) from its step-250 value. Under the assumption
that $\delta$ scales with $\eta$ on an unchanged trajectory, which we have not tested, nearest rounding would need about
10 times the learning rate for the first value to cross by step 150, and about 128 times for 10\% of those with a boundary in their direction to cross.

The dead zone binds in 16-bit as well. \armA{}'s served BF16 values changed 10.0, 10.8, 11.4 and 12.1\% at steps 100,
125, 150 and 175, 5.4 points of which started at 0; of the values with magnitudes between $10^{-2}$ and $10^{-1}$
(65\% of all), 0.15\% changed by step 150.

\paragraph{What a fixed-threshold export changes.} Under the fixed threshold, outward and inward flips of a weight
cannot both occur while $r_\text{out}/2 + r_\text{in}/2 < 1$, with $r_\text{out}$ and $r_\text{in}$ the largest $r$ a weight
reaches away from and towards zero, so with $r \le 0.17$ through step 250 each weight moves one way. If the
thresholds are independent of $\delta$, the grid is fixed and the BF16 cast before the encode is unbiased, the
expected share of changed codes is $\frac1N\sum_i\min(r_i,2)/2$ (with $r = 0$ for unmoved values and for outward moves
at the top code). The prediction matches the measured share within the resolution of the displacement histogram it is computed from (about $\pm12\%$): 0.134\% and 0.161\% of NVFP4 codes in the exports of
\armB{}'s masters at steps 100 and 150, 0.159\% for \armD{}'s step-150 masters, and 1.76\% of MXFP8 values for \armB{}
at step 150. For \armB{} this checks the encoder; for \armD{} it shows no detectable feedback between thresholds and
displacement. The test is on counts, not on which weights flip.

\paragraph{First and second order.} For thresholds independent across weights, the expected change in the objective
$J$ when a stochastic export of $\theta^{(0)} + \delta$ is served is
\begin{equation}\label{eq:expansion}
E_u J - J_0 = \nabla J\cdot\delta + \tfrac12\delta^\top H\delta + \tfrac12\sum_i H_{ii}\,g_i^2 f_i(1-f_i) + R_3,
\end{equation}
where $J_0$, $\nabla J$ and $H$ are the objective, its gradient and its Hessian at $\theta^{(0)}$, $g_i$ and $f_i$ are
weight $i$'s grid step and position within it (Eq.~\ref{eq:rounding}) at $\theta^{(0)}+\delta$, the third term is the variance of the rounding and $R_3$ assumes that $J$ is smooth over one 4-bit step.
Stochastic rounding delivers the first-order term in expectation. Nearest rounding serves $\delta_n$, zero on weights
that have not crossed a boundary and whole gaps on those that have, and loses $\nabla J\cdot(\delta-\delta_n)$; for \armB{}'s
NVFP4 weights, none of which crosses, that is their whole first-order term. One export is one draw, but its spread is small in
our data: two threshold seeds differ by $-0.4 \pm 1.0$ points (Appendix~\ref{app:draws}).

The controls are built on this expansion. A random-sign export keeps every $|\delta_i|$, and with it $\tfrac12\sum_i H_{ii}\delta_i^2$ (its rounding variance
differs where inward and outward gaps differ: at codes 2 and 4 and at the top code), while its first-order term is zero in expectation; it measures what displacement and rounding
noise do without the learned direction. Real minus reversed export is $2\nabla J\cdot\delta$ plus terms we assume
small. The even part, half the sum of real and reversed export minus the base, is $-0.1 \pm 1.1$ points for \armD{} at
step 150 (the odd part, half their difference, $+8.9 \pm 1.2$); this says that curvature along $\delta$ and rounding variance together are small
at this scale; linearity at other scales is untested.